\RequirePackage[T1]{fontenc}
\documentclass[letterpaper,10pt,journal,twoside]{IEEEtran}
\usepackage{cite,amsmath,amssymb,booktabs,graphicx,xcolor,colortbl}
\usepackage[hidelinks,bookmarks=true]{hyperref}
\definecolor{winbg}{HTML}{E3F3DC}
\hypersetup{pdftitle={FastWhirl: Accelerating and Stabilizing Policy Learning for In-Hand Manipulation},pdfauthor={Jiaju Yin, Ke Zhang, Jie Tan, Lixin Xu, Renjing Xu}}
\newcommand{\twin}{\mbox{Twin-MinG}}
\newcommand{\degm}{^{\circ}}
\let\fwcite\cite
\renewcommand{\cite}[1]{\textcolor{black}{\fwcite{#1}}}
\begin{document}
\ifdefined\XeTeXversion\fi
\raggedbottom
\title{{FastWhirl: Accelerating and Stabilizing\\Policy Learning for In-Hand Manipulation}}
\author{{\large Jiaju~Yin$^{1,2,*}$\quad Ke~Zhang$^{1,2,*}$\quad Jie~Tan$^{2}$\quad Lixin~Xu$^{1,2}$\quad Renjing~Xu$^{1,\dagger}$}}
\markboth{FastWhirl \quad $\cdot$ \quad Preprint}{FastWhirl \quad $\cdot$ \quad Preprint}
\makeatletter
\IEEEaftertitletext{%
  \vspace{-34pt}
  \begin{minipage}{\textwidth}
  \def\@captype{figure}
  \centering
  {\normalsize $^{1}$\,The Hong Kong University of Science and Technology (Guangzhou)\qquad $^{2}$\,BrainCo}\par
  {\small $^{*}$\,Equal contribution\qquad $^{\dagger}$\,Corresponding author}\par
  \vspace{3pt}
  {\small{\textbf{Project page:}}\enspace\href{https://fastwhirl.github.io/}{\nolinkurl{https://fastwhirl.github.io/}}%
  \qquad{\textbf{Code:}}\enspace\href{https://github.com/JiajuYin/FastWhirl}{\nolinkurl{https://github.com/JiajuYin/FastWhirl}}}\par
  \vspace{5pt}
  \includegraphics[width=.97\linewidth]{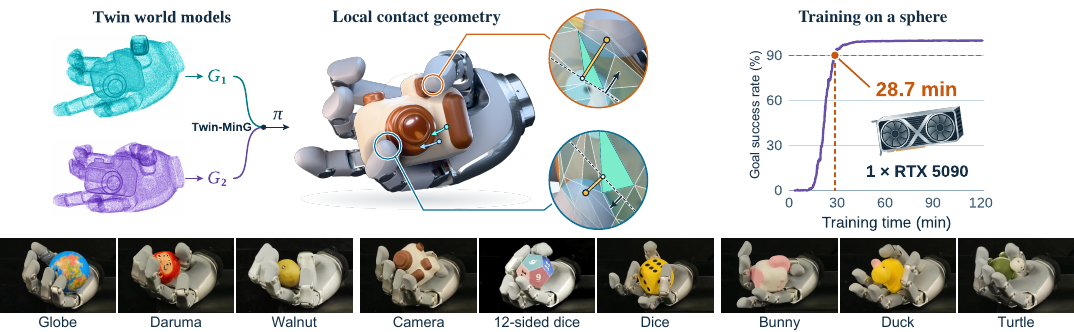}
  \caption{{FastWhirl reaches a 90\% goal success rate on a simulated sphere in \textbf{28.7 minutes on a single NVIDIA RTX~5090}. The bottom row shows zero-shot transfer of a single multi-object policy to a Revo3 hand reorienting nine unseen objects.}}
  \label{fig:first}
  \end{minipage}\par\vspace{4pt}}
\makeatother
\maketitle

\begin{abstract}
Dexterous in-hand manipulation policies enable robots to reorient objects without setting them down, a skill needed in everyday tasks such as flipping a pencil to use its eraser.
Many existing methods rely on model-free reinforcement learning, but training a policy this way can take hours even for a single object.
We present FastWhirl, a pipeline for fast and stable policy learning that uses a differentiable hand--object world model to trace how finger commands affect object motion over several steps.
Rapid changes in contact can cause gradients to explode, so we recompute finger positions and velocities relative to the object's surface and clip gradients at each predicted step.
To improve generalization to unseen objects, we train the policy with two world models and give more weight to the lower predicted return.
On a single NVIDIA RTX~5090, FastWhirl reaches a 90\% goal success rate in simulation after 28.7 minutes of single-object training and 3.09 hours of multi-object training.
Our universal policy transfers zero-shot from simulation to a physical robotic hand and reliably reorients objects of different shapes.
\end{abstract}


\section{Introduction}
\IEEEPARstart{M}{anipulating} objects within the hand is central to dexterity.
To insert a key into a lock with one hand, for example, a robot may need to turn the key between its fingers and hold it at the target orientation.
However, many existing methods for in-hand reorientation rely on model-free reinforcement learning~\cite{openai,dextreme,viserdex}.
Teaching a hand to reach successive target orientations this way can require millions of simulated interactions, making training computationally expensive.

Teacher--student pipelines also incur the cost of distillation.
\mbox{ViserDex}~\cite{viserdex} trains a teacher with access to contact forces and object velocities, then distills its policy into a student that acts without these signals.
For cube reorientation on a single RTX~4090, the two stages take 26 and 16 hours, respectively.
Inspired by SuperMimic~\cite{supermimic}, we use a differentiable world model to accelerate reinforcement learning.
The model lets us trace how an earlier finger command affects the return as multiple fingers make and break contact.
However, when we adapted SuperMimic to multi-object reorientation, backpropagating through these contact transitions produced gradient spikes that stalled learning.

\begin{figure*}[t]
\centering
\includegraphics[width=.97\textwidth]{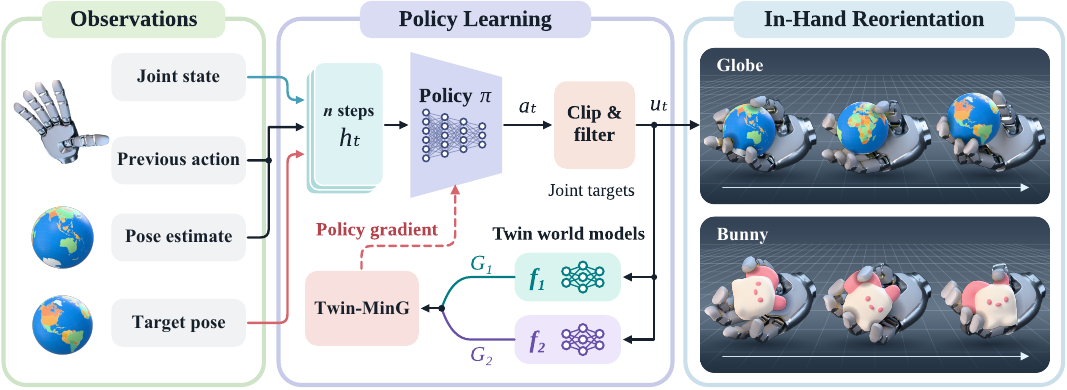}\vspace{-4pt}
\caption{{\textbf{Overview of the FastWhirl pipeline.} The policy maps recent observations and previous actions to joint commands. During training, twin world models predict future hand and object states. \twin{} penalizes disagreement between the predicted returns $G_1$ and $G_2$. At test time, the multi-object policy reorients seen and unseen objects without either world model.}}
\label{fig:arch}
\end{figure*}

FastWhirl addresses these challenges with a hand--object world model that recomputes finger positions and velocities relative to the object's surface at every predicted step.
We clip state gradients at each step to keep abrupt contact changes from dominating policy updates.
For multi-object training, twin world models evaluate the policy from the same grasp (Fig.~\ref{fig:first}).
Favoring the lower return limits overestimation when one model misses a slip.
To deploy the policy on a physical hand, we also model the finger actuators.
PACE~\cite{pace} estimates friction from joint trajectories and assumes that motors closely track commanded torques.
When we fit joint angles alone, errors in motor torque and friction can cancel out.
The resulting model may mispredict fingertip forces during fine manipulation.
We therefore introduce \emph{Dynamics Identification from Current and Encoder Measurements} (DICE), which uses motor currents to constrain torque while fitting joint trajectories.
Our contributions are as follows.
\begin{enumerate}
\item We developed a differentiable \emph{hand--object world model} with per-step gradient clipping to stabilize learning across contact changes.
\item We introduced a \emph{multi-object world model} that compares two closed-loop rollouts of the same policy, reducing return overestimation and improving grasp stability on unseen objects.
\item We presented \emph{DICE} for five-finger system identification, capturing how friction affects finger motion and how the two motors at the base of the thumb share the load across both joints.
\end{enumerate}

\section{Related Work}
\subsection{Dexterous In-Hand Manipulation}
Robotic hands have learned to reorient a block to successive targets~\cite{openai,dextreme} and to generalize across thousands of shapes~\cite{chen}.
Proprioception~\cite{qi} and tactile feedback~\cite{yin} help maintain a stable grasp.
ViserDex~\cite{viserdex} measures how many targets the hand reaches before dropping the object. REVEAL~\cite{reveal} keeps the object steady while a visual agent chooses the next view.

DeXtreme~\cite{dextreme} trained a block reorientation policy for 2.5 days on eight NVIDIA A40 GPUs.
In \mbox{ViserDex}~\cite{viserdex}, a recurrent student imitates a teacher with access to the full simulator state.
For a cube, teacher training takes 26 hours and distillation another 16 hours on one RTX~4090.
For more complex shapes, the teacher alone takes about 90 hours on two GPUs.
These long training runs make faster policy learning essential for extending in-hand reorientation to more objects.

\subsection{Model-Based Policy Learning}
World models can guide online planning~\cite{nagabandi,tdmpc,tdmpc2} or provide training experience~\cite{mbpo,dreamer,daydreamer}.
\mbox{TD-MPC} evaluates short action sequences in latent space and uses a learned value function to score their final states.
DreamerV3 trains its actor and critic on imagined trajectories, so the actor selects actions without online planning.

Differentiating through rollouts~\cite{macc,shac,supermimic,dexify} can amplify gradients at contact changes~\cite{suh,ahac}.
Model ensembles~\cite{pets,mopo} help quantify uncertainty, while twin critics~\cite{td3} limit value overestimation.
To stabilize learning and avoid overvaluing a grasp when one model misses a slip, FastWhirl clips state gradients at each step and favors the lower return from twin world models.

\subsection{Dynamic Control and Sim-to-Real Transfer}
Friction affects the fingertip forces needed to control sliding~\cite{cole}.
DeXtreme~\cite{dextreme} randomizes friction and object mass.
ViserDex~\cite{viserdex} varies the appearance of 3D Gaussian reconstructions to render training images for a monocular pose estimator.

Prior work models tendon friction~\cite{lifinger} and relates motor current to joint torque~\cite{zhaoforce}.
Trajectory matching can identify controller gains~\cite{hufinger}, friction and inertia~\cite{ruan}, or delay~\cite{pace}.
Fitting joint motion alone~\cite{kovalev} does not directly constrain motor torque, so excess torque can mask excess friction.
DICE jointly fits angles and motor currents to separate drive torque from frictional losses during fine manipulation.

\section{Method}
\label{sec:method}
Starting from simulated grasps, FastWhirl improves the policy by differentiating through short predictions of hand and object motion (Fig.~\ref{fig:arch}).
Two world models evaluate the policy during multi-object training.
DICE identifies the physical hand's dynamics from joint angles and motor currents.

\subsection{Task and Control Interface}
\label{sec:task}
The 21-joint Revo3 must reorient an object to successive targets without dropping it.
We sample two angles independently and uniformly from $[-\pi,\pi]$ and apply them about the $x$ and $y$ axes to define the target orientation.
Completing a hold triggers a new target without resetting the grasp.
A trial ends after 20~s, 50 goals, or a drop, defined as the object center moving more than 0.30~m from the hand base.

\textbf{Policy and control.}
{At step $t$, the policy $\pi$ reads a window $h_t$ of the most recent $n$ observations sampled at 20~Hz. Each observation includes the joint state, recent actions, estimated object pose, target orientation, estimated orientation error, base position and time remaining.}
Only the world models and critics receive simulator state and physical parameters.
The policy maps $h_t$ to logits $z_t$, one per joint, and outputs the bounded action $a_t=\pi(h_t)=\tanh z_t$.

The hand holds the reference posture $q_{\mathrm{ref}}$ for 0.4~s. Each action then offsets the reference angles by up to 0.5~rad.
Both simulator and model clip the angles to the lower and upper limits $q_{\min}$ and $q_{\max}$ and average them with the previous command $u_{t-1}$ to obtain the joint target $u_t$,
\begin{equation}
 u_t=\tfrac12 u_{t-1}+\tfrac12\operatorname{clip}
 (q_{\mathrm{ref}}+0.5a_t,q_{\min},q_{\max}).
 \label{eq:cmd}
\end{equation}

\textbf{Reward.}
Let $e_t$ denote the angular error in radians at the end of step $t$.
The indicator $b_t$ marks the step at which the hand completes a hold, and $w_{\mathrm{hold}}$ sets the bonus weight.
Both the angular error and speed must remain below their thresholds throughout the hold (Sec.~\ref{sec:control}).
With control period $\Delta t=0.05$~s, the base reward is
\begin{equation}
 r_t=\Delta t\left[(e_t+0.1)^{-1}+w_{\mathrm{hold}}b_t-C_t\right].
 \label{eq:reward}
\end{equation}
The cost $C_t$ penalizes joint speed, deviation from $q_{\mathrm{ref}}$, action magnitude and first and second differences of successive actions.
Early in training, we also reward reductions in $e_t$. The weight of this bonus gradually decreases to zero.

\subsection{Hand--Object World Model}
\label{sec:geometry}
The same finger motion can close a gap, press against a face or slide along an edge.
To distinguish these cases, we recompute local geometry relative to the moving object at every predicted step.

\textbf{Object-relative motion.}
Forward kinematics gives the position $x_k$ and velocity $\dot x_k$ of each hand point $k$ in the hand frame.
We sample 21 points on the links, five on the fingertips and four on the palm.
Let $x$, $v$ and $\omega$ be the object center, linear velocity and angular velocity in the same frame.
The orientation matrix $R$ maps object-frame vectors into the hand frame.
In object coordinates the relative position $p_k$ and velocity $w_k$ are
\begin{equation}
 \begin{aligned}
 p_k &=R^\top(x_k-x),\\
 w_k &=R^\top\!\left[\dot x_k-v-\omega\times(x_k-x)\right].
 \end{aligned}
 \label{eq:relative}
\end{equation}
Subtracting the local surface velocity makes $w_k$ zero when the fingertip moves with the surface, even as the object turns.

For face $j$ of the convex hull, let $n_j$ be its outward unit normal and $\alpha_j$ its plane offset.
The signed margin $d_k=\max_j(n_j^\top p_k+\alpha_j)$ is positive outside the hull.
We use the maximizing face's normal $n_k^\star$.
Near an edge, the margin can differ from the Euclidean distance to the surface.
For a sphere of radius $r$, we use $d_k=\|p_k\|_2-r$ and the radial unit normal.
Stacking $(p_k,w_k,d_k,n_k^\star)$ over all hand points gives the local features $g_t$.
We divide positions, velocities and margins by 5~cm, 0.5~m/s and 2~cm, respectively.

\textbf{Predicting the next grasp.}
The 57 features of the physical state $y_t$ describe the joint angles $q_t$ and velocities $\dot q_t$, the object pose, and its linear and angular velocities.
For the 21 joint targets $u_t$, we encode the current tracking error and its one-step extrapolation as $\eta_t=(u_t-q_t,\,u_t-q_t-\Delta t\,\dot q_t)$.
The context $c$ includes dynamics parameters, bounding-box dimensions and signed margins sampled on a sphere around the object.
A multilayer perceptron $f_\phi$ with layer normalization and SiLU activations predicts a state increment from these inputs and the local features $g_t$. The predicted next state is
\begin{equation}
 \widehat y_{t+1}=y_t\oplus f_\phi(y_t,u_t,\eta_t,g_t,c).
 \label{eq:dynamics}
\end{equation}
Six of the 57 state features encode object orientation as the first two columns of $R$.
We predict the change in orientation as a three-dimensional vector, so the full state increment has 54 components.
After restoring physical units, $\oplus$ converts this vector to a matrix $\Delta R$, updates $R$ to $\Delta R\,R$, and adds the remaining increments directly.
We recompute $g_{t+1}$ from the predicted grasp.

\textbf{Model fitting.}
We replay recorded actions from a simulated grasp, feeding each prediction back into the model.
We retain the transition before a reset and mask all later steps.
We normalize each error by the standard deviation of the corresponding one-step change, using a positive floor for nearly stationary variables.
For a normalized error $\xi$, the loss $\ell(\xi)=18(\sqrt{1+(\xi/3)^2}-1)$ limits the influence of large errors.
We weight the six groups of state errors separately, assigning the largest weight to orientation.

We also supervise point positions and velocities in both frames and the surface margins.
We scale position and margin errors by 1~cm and velocity errors by 0.1~m/s.
For each of these five groups we apply $\ell$ to the root mean square of the scaled errors.
We add half the mean of these losses to the state loss and discount later prediction steps exponentially.

\textbf{Gradients at contact changes.}
A small error in contact timing can grow as the policy reacts to successive predictions~\cite{suh}.
To prevent a single trajectory from dominating an update, we clip state gradients at each predicted step.
We set the threshold to three times the 90th percentile of gradient norms in the batch, with a higher minimum for model fitting than for policy updates.
We also clip each model's parameter gradient norm.
The forward pass counts only completed holds.
During backpropagation, smooth approximations of the angle and speed tests provide a scaled surrogate gradient.
We enforce a minimum $\tanh$ slope only when an update moves a saturated logit toward zero.

\subsection{Twin World Model}
\label{sec:twin}
\begin{figure}[t]
\centering
\includegraphics[width=.83\columnwidth]{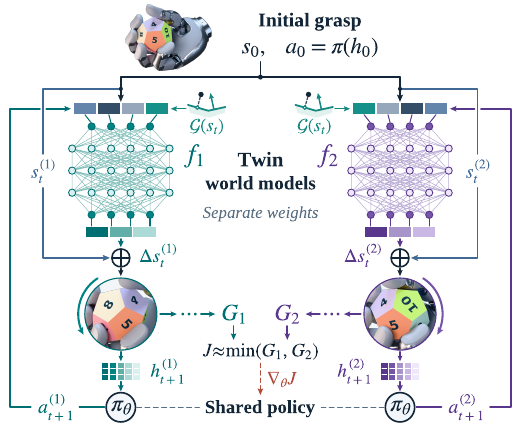}
\caption{\textbf{Twin world models.} Each model uses $g_t=\mathcal{G}(s_t)$ to update the physical part $y_t$ of $s_t$ via~\eqref{eq:dynamics}. We train the shared policy to maximize a smooth minimum of the two rollout returns. Grasps are illustrative.}
\label{fig:twins}
\end{figure}

A model that misses a slip can make an unstable grasp appear rewarding.
We independently initialize two copies $f_1$ and $f_2$ of the model in~\eqref{eq:dynamics} and fit them to separate batches from one replay buffer.
Both rollouts start from the same grasp, observation history and sensor state.
The branches share noise samples and candidate targets.
After the first action, the shared policy reacts to each predicted grasp separately (Fig.~\ref{fig:twins}).
This lets the policy recover from a slip in one branch even if the other predicts a stable grasp.

\textbf{Return estimation.}
Each world model rolls the policy forward for $H$ steps. Since a rollout can end before the hand completes a hold, we use the critics to estimate the value of the final grasp.
Let $s_t$ denote the full state available to the critics at step $t$, including the physical state $y_t$, task progress and physical parameters.
Let $V(s_t)$ be the lower of the two online critic estimates.
Within each branch, we set $L_H=V(s_H)$ and compute the $\lambda$-return $L_t$ for $t=H-1,\ldots,0$,
\begin{equation}
 L_t=r_t+\gamma m_t\big[(1-\lambda)V(s_{t+1})+\lambda L_{t+1}\big].
 \label{eq:value}
\end{equation}
The discount factor is $\gamma\simeq0.985$ and $\lambda=0.95$ controls the weight on the recursive return.
As the distance between the object center and the hand base increases, the continuation weight $m_t$ decreases along a sigmoid curve centered at the drop threshold.
We bootstrap at time limits.
For each branch $i\in\{1,2\}$, the return $G_i$ equals $L_0$ minus a quadratic penalty on logit magnitudes above a preset threshold.

\textbf{Policy update.}
We compare returns after each branch has had the opportunity to recover.
Taking the lower reward at every step could combine failures from incompatible grasps.
We maximize the batch mean of
\begin{equation}
 J_\beta=\tfrac12(G_1+G_2)-\beta\sqrt{(G_1-G_2)^2+\varepsilon}.
 \label{eq:ming}
\end{equation}
The coefficient $\beta$ sets the penalty for disagreement, and $\varepsilon=10^{-6}$ smooths the absolute difference near a tie.
At $\beta=0$ we recover the mean return.
At $\beta=0.5$, the objective approximates $\min(G_1,G_2)$ to within $0.0005$.
We call this choice \twin{}.
Both branches contribute equally at a tie. As the gap grows, the lower-return branch receives more weight.

We freeze model and critic parameters during policy updates and differentiate through their inputs.
Both critics learn from the mean of the two targets at the shared starting state and sample later states equally from both branches.
We compute the critic targets using moving-average networks with decay 0.9 and a separate mixing weight $\lambda\simeq0.926$ in~\eqref{eq:value}.

\subsection{DICE System Identification}
\label{sec:sys}
Excess motor torque can mask excessive friction when fitting joint angles alone.
Dynamics Identification from Current and Encoder Measurements (DICE) uses motor phase current to constrain drive torque while fitting joint motion.
We record the commanded positions, controller gains, joint angles and motor currents of all five fingers.

\textbf{Actuator dynamics.}
The controller requests current from position and velocity errors.
We fit a separate scale for each term.
The phase current $I$ tracks this request with a first-order lag and a speed-dependent limit.
For finger configuration $q$, the net motor torque $\tau_m$ is
\begin{equation}
 \tau_m=K_{\mathrm t}\,\rho(q)\,I-\tau_{\mathrm{loss}}.
 \label{eq:torque}
\end{equation}
Here $K_{\mathrm t}$ is the torque constant and $\rho(q)$ is the configuration-dependent mechanical leverage.
The resisting torque $\tau_{\mathrm{loss}}$ accounts for viscous and load-dependent friction, backlash and resistance from the finger covering at large flexion.

\textbf{Coupled thumb joints.}
Two motors drive the two joints at the thumb base.
The normalized joint and motor angle vectors $\mathbf q_j$ and $\mathbf q_m$ satisfy $\mathbf q_m=T\mathbf q_j$, where
$T=\tfrac{1}{\sqrt{2}}\left[\begin{smallmatrix}1&1\\1&-1\end{smallmatrix}\right]$.
We apply current limits and friction to each motor before mapping the motor torques $\boldsymbol\tau_m$ to joint torques $\boldsymbol\tau_j=T^\top\boldsymbol\tau_m$.
At equal joint speeds, motion in the same direction drives only the first motor, whereas motion in opposite directions drives only the second.
For two ideal motors with individual torque limit $\tau_{\max}$, the joint torques satisfy $\|\boldsymbol\tau_j\|_1\leq\sqrt{2}\tau_{\max}$.
Torque used at one joint reduces what the other can deliver.

\textbf{Joint fitting of motion and current.}
We estimate the command delay and the time offset of the current measurements with a robust loss.
For an integration step starting at time $t_k$ with duration $\Delta$ and command delay $d$, we average the recorded command over $[t_k-d,t_k+\Delta-d]$.
This accounts for command changes within a step and lets us resolve delays shorter than $\Delta$.

We initialize the mechanical parameters by inverse dynamics and fit all joints of each finger together in forward simulation.
For a recording, let $\mathbf q$ and $\mathbf I$ denote the measured angle and current trajectories.
Their simulated counterparts $\widehat{\mathbf q}(\theta)$ and $\widehat{\mathbf I}(\theta)$ depend on the finger's mechanical and actuator parameters $\theta$.
We estimate these parameters by minimizing the joint fitting loss $\mathcal L$,
\begin{equation}
 \widehat\theta=\arg\min_\theta \mathcal L\!\left(
 \frac{\widehat{\mathbf q}(\theta)-\mathbf q}{\mathbf s_q},
 \frac{\widehat{\mathbf I}(\theta)-\mathbf I}{\mathbf s_I}\right).
 \label{eq:dice}
\end{equation}
Here $\widehat\theta$ is the fitted parameter vector.
We divide the residuals elementwise by $\mathbf s_q$ and $\mathbf s_I$, which measure the variation in the recorded angles and currents, respectively.
The controller uses simulated joint angles and velocities, so a lag in one step changes the current requested at the next.

\section{Experiments}
\label{sec:control}
\noindent\resizebox{\columnwidth}{!}{We design experiments to answer the following five questions.}\par
\begin{list}{}{%
  \settowidth{\labelwidth}{\textbf{Q5.}}%
  \setlength{\labelsep}{0.5em}%
  \setlength{\leftmargin}{\dimexpr\labelwidth+\labelsep\relax}%
  \setlength{\topsep}{3pt}\setlength{\itemsep}{1pt}\setlength{\parsep}{0pt}}
\item[{\hyperref[exp:1]{\textbf{Q1.}}}] How long does FastWhirl take to train a reliable policy on a single GPU?
\item[{\hyperref[exp:2]{\textbf{Q2.}}}] How well does FastWhirl learn multi-object reorientation and generalize to unseen objects?
\item[{\hyperref[exp:3]{\textbf{Q3.}}}] Which design choices matter most for FastWhirl?
\item[{\hyperref[exp:4]{\textbf{Q4.}}}] How can we minimize the sim-to-real gap?
\item[{\hyperref[exp:5]{\textbf{Q5.}}}] How well does the multi-object policy transfer zero-shot to real-world objects?
\end{list}

\textbf{Experiment setup.}
We use a 21-DoF BrainCo Revo3 right hand in simulation and on hardware.
We randomly select ten objects from the YCB~\cite{ycb} and EGAD~\cite{egad} datasets for multi-object training.
The set comprises a rounded die, a ball, a baseball, a lemon, an apple, a peach, a cylinder, a soup can, an octagonal prism and a flowerpot.
For single-object training, we use a 65~mm sphere whose surface geometry is the same in every orientation.
In simulation, completing a goal requires an orientation error below 0.15~rad for 0.15~s on the sphere or below 0.10~rad for 0.50~s in the multi-object task.
In both tasks, angular speed must stay below 0.5~rad/s throughout the hold.

\textbf{Training.}
We simulate the hand at 120~Hz in Isaac Lab with Newton MJWarp.
We run 1,536 parallel environments for the sphere and 1,500 for multi-object training.
We randomize the initial grasp, friction, object mass, joint stiffness and damping, and perturb encoder and pose measurements.
{Each iteration collects two control steps per environment. We use AdamW for the world models and Adam for the policy and critics.}

\textbf{Metrics.}
{We pool event counts across objects and compute the goal success rate $P$ and the drop rate as}
\begin{equation}
 {P=100\,\frac{G}{G+D+Z},}\qquad
 {\mathrm{Drop}=100\,\frac{D}{G+D+Z}.}
 \label{eq:score}
\end{equation}
{Here $G$ is the number of completed goals, $D$ the number of object drops, and $Z$ the number of timeouts without a completed goal. The drop rate measures drops per 100 events. We also report goals per drop ($G/D$).}
The {trial success rate $\mathrm{SR}_{\geq K}$} is the percentage of 20~s trials in which the hand completes at least $K$ consecutive goals without dropping the object at any point.
{Three goals followed by a drop count as four events and one failed trial for any $K$.}
We average trial success rates across objects.

We evaluate for 1,200 control steps with sensor noise and no exploration, using exponentially averaged weights for FastWhirl. Multi-object tests use 50 parallel environments per object. Each resets after every trial. Only completed trials count toward $\mathrm{SR}_{\geq K}$.

\subsection{\texorpdfstring{{Training Time on a Single GPU}}{Training Time on a Single GPU}}
\label{exp:1}
\begingroup

To answer Q1, we time training on a single RTX~5090 until the goal success rate first reaches 90\%.
We include warm-up, simulation and parameter updates but exclude initialization and evaluation.
During exploration, we compute $P$ over the last 80 iterations for the sphere and 220 for multi-object training, with at least 45 events in either window.

\textbf{Single-object training.}
On the sphere, FastWhirl reaches the threshold after \textbf{28.7 minutes} using one world model.
The training window contains 1,353 completed goals, 92 drops and 56 timeouts without a goal, giving $P=90.14\%$.
We did not evaluate a separate checkpoint at that time.

Table~\ref{tab:sphere} reports trial success at the evaluated checkpoints. At 1,000 iterations (23.4 minutes), FastWhirl reaches at least one target without dropping the sphere in 925 of 1,583 trials (58.43\%).

\begin{table}[!t]
\centering
{
\caption{Trial success on the sphere at the evaluated checkpoints.}
\label{tab:sphere}
\small
\setlength{\tabcolsep}{2pt}
\begin{tabular*}{\columnwidth}{@{\extracolsep{\fill}}lrr@{}}
\toprule
Policy & Training time (min)$\downarrow$ & $\mathrm{SR}_{\geq 1}$ (\%)$\uparrow$\\
\midrule
PPO + DAgger & $\approx$437 & 10.61\\
SuperMimic-style & 147.6 & 17.89\\
FastWhirl (1,000 iter.) & \textbf{23.4} & \textbf{58.43}\\
\bottomrule
\end{tabular*}
}
\end{table}

Under the same experimental setup, the SuperMimic-style policy~\cite{supermimic} reaches 17.89\% after 147.6 minutes, and a recurrent DAgger student distilled from a privileged PPO teacher reaches 10.61\% after approximately 437 minutes. These checkpoints have different training budgets.

\textbf{Multi-object training.}
With the longer 0.50~s hold, one policy for ten objects reaches a 90\% goal success rate after an average of 4,622 iterations (3.09 hours).
Across three seeds, this takes 2.86--3.45 hours. The full 16,000 iterations used for generalization take 10.22 hours on average.
\endgroup

\begin{table}[!t]
\centering
{
\caption{Multi-object reorientation {on 10 training objects and 15 unseen objects}. $P$ and $\mathrm{SR}_{\geq 3}$ are percentages{, and {$G/D$} denotes goals per drop}.}
\label{tab:success}
\fontsize{7.5}{9.2}\selectfont
\renewcommand{\arraystretch}{1.12}
\setlength{\tabcolsep}{1.2pt}
\begin{tabular*}{\columnwidth}{@{\extracolsep{\fill}}lrrrr@{\hspace{5pt}}rrr@{}}
\toprule
& &\multicolumn{3}{c}{10 training objects} & \multicolumn{3}{c}{{15 unseen objects}}\\
\cmidrule(lr){3-5}\cmidrule(l){6-8}
Method & Steps$\downarrow$ & $P\uparrow$ & $\mathrm{SR}_{\geq 3}\uparrow$ & {$G/D\uparrow$} & {$P\uparrow$} & $\mathrm{SR}_{\geq 3}\uparrow$ & {$G/D\uparrow$}\\
\midrule
PPO + DAgger & 270M & 0.68 & 0.00 & 0.04 & {0.33} & 0.00 & {0.02}\\
SuperMimic-style & 60M & 4.41 & 0.60 & 0.05 & {2.07} & 0.09 & {0.02}\\
PPO + ADR + DAgger & 407M & 13.22 & 0.07 & 0.46 & {6.91} & {0.00} & {0.22}\\
PPO + ADR (teacher) & 394M & 22.99 & 0.39 & 0.94 & {11.74} & {0.09} & {0.46}\\
\textbf{FastWhirl (ours)} & \textbf{48M} & \textbf{{97.22}} & \textbf{{78.81}} & \textbf{{35.61}} & \textbf{{95.71}} & \textbf{{70.90}} & \textbf{{24.15}}\\
\bottomrule
\end{tabular*}
}
\end{table}

\begin{figure*}[!t]
\centering
{
\includegraphics[width=.97\linewidth]{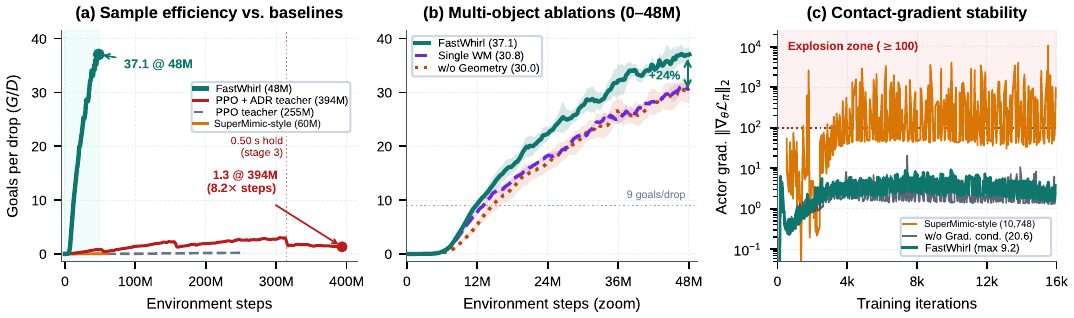}
\caption{\textbf{Multi-object training on ten objects.} (a) FastWhirl reaches 37.1 goals per drop in 48~M steps. The PPO + ADR teacher switches to the full 0.50~s hold at 315~M steps. (b) The first 48~M steps of training with and without local geometry or a second world model. Shading shows the standard error. (c) Actor gradient norms before clipping. The peak is 10,748 for the SuperMimic-style baseline and 9.2 for FastWhirl.}
\label{fig:ablation_curves}
}
\end{figure*}

\begin{table*}[!t]
\centering
{
\caption{{Ablation of core modules across the 15 unseen objects. Bold marks the best value in each column.}}
\label{tab:modules}
\small
\renewcommand{\arraystretch}{1.12}
\setlength{\tabcolsep}{3.6pt}
\begin{tabular*}{.985\linewidth}{@{\extracolsep{\fill}}lrrrrrrrr@{}}
\toprule
& \multicolumn{3}{c}{$\mathrm{SR}_{\geq 3}$ by shape (\%)$\uparrow$} & \multicolumn{5}{c}{All 15 unseen objects}\\
\cmidrule(lr){2-4}\cmidrule(lr){5-9}
Variant & Curved & Faceted & Complex & $\mathrm{SR}_{\geq 1}$ (\%)$\uparrow$ & $\mathrm{SR}_{\geq 3}$ (\%)$\uparrow$ & $\mathrm{SR}_{\geq 5}$ (\%)$\uparrow$ & {Drop rate (\%)$\downarrow$} & Goals per drop$\uparrow$\\
\midrule
Without local geometry & {72.8} & {63.8} & {52.1} & {70.8} & {62.9} & {52.8} & {5.44} & {17.26}\\
Without gradient conditioning & {58.1} & {52.9} & {36.3} & {65.2} & {49.1} & {27.1} & {8.99} & {9.83}\\
Single world model & {74.7} & {65.5} & {51.9} & {70.2} & {64.1} & {55.8} & {5.25} & {17.94}\\
\textbf{FastWhirl (ours)} & \textbf{{80.2}} & \textbf{{70.2}} & \textbf{{62.3}} & \textbf{{75.7}} & \textbf{{70.9}} & \textbf{{61.9}} & \textbf{{3.96}} & \textbf{{24.15}}\\
\bottomrule
\end{tabular*}
}
\end{table*}

\subsection{\texorpdfstring{{Multi-Object Learning and Generalization}}{Multi-Object Learning and Generalization}}
\label{exp:2}
\begin{figure}[!t]
\centering
{
\includegraphics[width=.96\columnwidth]{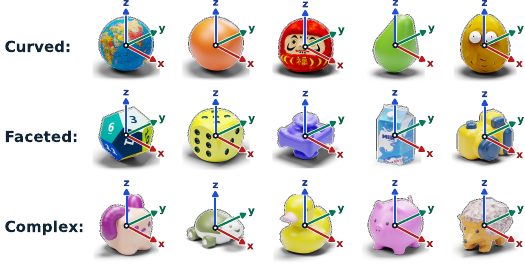}
\caption{\textbf{The {15} unseen objects grouped by shape.} The axes show the local coordinate frame of each object.}
\label{fig:transfer}
}
\end{figure}

{To answer Q2, we test a single policy on the ten training objects and a fixed set of 15 unseen objects. In simulation, we use the same five curved, five faceted and five complex objects for all generalization tests and ablations (Fig.~\ref{fig:transfer}). We test nine of them on hardware in Sec.~\ref{exp:5}.}

{\textbf{Model-free and world-model baselines.}
Table~\ref{tab:success} compares FastWhirl with a ViserDex-style PPO and DAgger policy~\cite{viserdex,ppo,dagger}, a DeXtreme-style recurrent PPO policy with automatic domain randomization (ADR)~\cite{dextreme} and a SuperMimic-style policy~\cite{supermimic}.
The baselines use 60--407 million training steps, or 1.25 to 8.5 times the 48 million steps used by FastWhirl.
On the training objects, FastWhirl achieves a {97.22\%} goal success rate and completes {35.61} goals per drop. The privileged PPO + ADR teacher reaches 22.99\% and 0.94 goals per drop.}

{On the ten training objects, FastWhirl reaches {78.81\%} on $\mathrm{SR}_{\geq 3}$. {On the 15 unseen objects, none of the baselines exceeds 0.09\% on $\mathrm{SR}_{\geq 3}$ or 0.46 goals per drop, whereas FastWhirl achieves a 95.71\% goal success rate, 70.90\% on $\mathrm{SR}_{\geq 3}$ and 24.15 goals per drop.}}

{For the ADR teacher, checking alignment at a single step yields a 57.61\% goal success rate on the training objects. Requiring a 0.50~s hold reduces this to 22.99\%. The corresponding rates for the student are 43.37\% and 13.22\%. Both policies can bring the object close to a target but have difficulty keeping it there.}

{\textbf{Generalization by shape.}
{All evaluations on the 15 unseen objects use identical initial pose distributions, sensor noise and the 0.50~s hold criterion across 50 environments per object.}
{FastWhirl generalizes reliably across all three shape categories, achieving 80.2\% on $\mathrm{SR}_{\geq 3}$ for curved objects, 70.2\% for faceted objects and 62.3\% for complex objects (Table~\ref{tab:modules}).}}

{Table~\ref{tab:strict_unseen} details zero-shot performance on each unseen object. Among curved shapes, FastWhirl exceeds 91\% goal success on every object, reaching 93.3\% on $\mathrm{SR}_{\geq 3}$ for the orange, 90.2\% for the Daruma and 84.5\% for the 44~mm walnut. Across faceted and complex shapes, the policy sustains 88.7\% on the 12-sided dice, 88.2\% on the dice, 89.0\% on the pig, 81.9\% on {the knobbled block} and 79.8\% on the camera, while elongated prisms and low-profile shells such as the milk carton and 37~mm-high turtle remain the most demanding geometries for multi-turn reorientation.}

\subsection{\texorpdfstring{{Ablation Study}}{Ablation Study}}
\label{exp:3}
{To answer Q3, we remove one component at a time and evaluate both training behavior (Fig.~\ref{fig:ablation_curves}) and zero-shot generalization across all 15 unseen objects (Table~\ref{tab:modules}).}

\begin{table*}[!t]
\centering
{
\caption{{Zero-shot performance of FastWhirl on 15 unseen objects. $P$ and $\mathrm{SR}_{\geq 3}$ are percentages. {$G/D$} denotes goals per drop.}}
\label{tab:strict_unseen}
\small
\renewcommand{\arraystretch}{1.28}
\setlength{\tabcolsep}{3pt}
\begin{tabular*}{.99\linewidth}{@{\extracolsep{\fill}}lrrrlrrrlrrr@{}}
\toprule
\multicolumn{4}{c}{Curved} & \multicolumn{4}{c}{Faceted} & \multicolumn{4}{c}{Complex}\\
\cmidrule(lr){1-4}\cmidrule(lr){5-8}\cmidrule(lr){9-12}
Object & {$P\uparrow$} & {$\mathrm{SR}_{\geq 3}\uparrow$} & {$G/D\uparrow$} & Object & {$P\uparrow$} & {$\mathrm{SR}_{\geq 3}\uparrow$} & {$G/D\uparrow$} & Object & {$P\uparrow$} & {$\mathrm{SR}_{\geq 3}\uparrow$} & {$G/D\uparrow$}\\
\midrule
Globe & {97.1} & {73.8} & {33.9} & 12-sided dice & {98.6} & {88.7} & {70.6} & Bunny & {95.9} & {75.0} & {23.2}\\
Orange & {99.4} & {93.3} & {163.5} & Dice & {98.6} & {88.2} & {71.9} & Turtle & {67.3} & {9.2} & {2.8}\\
Daruma & {98.8} & {90.2} & {81.3} & {Knobbled block} & {97.6} & {81.9} & {40.7} & Duck & {91.7} & {56.6} & {11.8}\\
Pear & {91.7} & {59.0} & {11.5} & Milk carton & {63.5} & {12.6} & {1.9} & Pig & {98.7} & {89.0} & {73.8}\\
Walnut & {97.6} & {84.5} & {40.0} & Camera & {96.9} & {79.8} & {31.8} & Hedgehog & {97.7} & {81.7} & {41.7}\\
\bottomrule
\end{tabular*}
}
\end{table*}

\begin{figure*}[!t]
\begin{minipage}[t]{\columnwidth}
\centering
\includegraphics[width=\columnwidth]{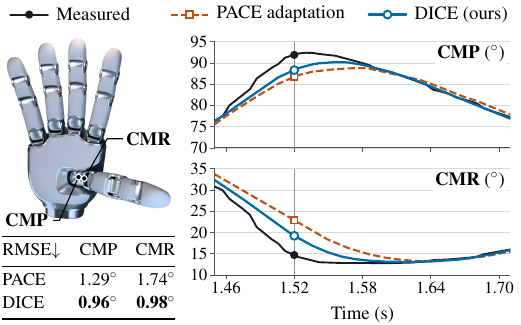}
\caption{{{\textbf{DICE system identification.}} Markers show the measured and predicted angles of the two coupled thumb joints at 1.52~s. The table reports RMSE over the full test.}}
\label{fig:thumb}
\end{minipage}\hfill
\begin{minipage}[t]{\columnwidth}
\centering
\includegraphics[width=\columnwidth]{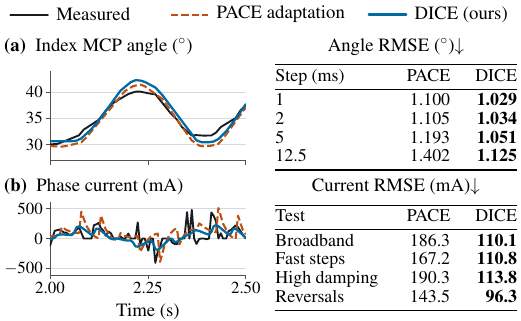}
\caption{{\textbf{Five-finger replay.} The traces show 0.5~s of index finger motion and motor current. The tables give full-test RMSE across all five fingers for (a) joint angles at four integration steps and (b) phase current at 2~ms.}}
\label{fig:replay}
\end{minipage}
\end{figure*}

{\textbf{Local geometry.}
We remove local features and hand-point supervision but keep global shape features.
Reaching 90\% goal success then takes 5,668 iterations instead of 4,622 (Fig.~\ref{fig:ablation_curves}b).
{Without explicit fingertip-to-surface margins and relative velocities, the model mispredicts contact engagement on unfamiliar contours: across all 15 unseen objects, $\mathrm{SR}_{\geq 3}$ drops from 70.9\% to 62.9\%, five-goal endurance $\mathrm{SR}_{\geq 5}$ falls by 9.1 percentage points (from 61.9\% to 52.8\%), and goals per drop decrease from 24.15 to 17.26.}}

{\textbf{Gradient conditioning.}
The actor gradients spike repeatedly in the SuperMimic-style baseline (Fig.~\ref{fig:ablation_curves}c). Without conditioning, the peak gradient norm in FastWhirl rises from 9.2 to 20.6. {Unclipped contact transitions severely destabilize multi-turn finger gaiting on unseen geometries, more than doubling the drop rate from 3.96\% to 8.99\% and reducing $\mathrm{SR}_{\geq 3}$ from 70.9\% to 49.1\% (9.83 goals per drop).}}

{\textbf{Twin world models.}
A single model takes more iterations to reach 90\% goal success (5,065 vs.\ 4,622), {and optimistic single-rollout value estimates leave the policy vulnerable when an unseen object slips.}
{Evaluating closed-loop recovery across twin rollouts improves $\mathrm{SR}_{\geq 3}$ in every shape category---from 74.7\% to 80.2\% on curved shapes, 65.5\% to 70.2\% on faceted shapes, and 51.9\% to 62.3\% on complex shapes---while lowering the overall drop rate from 5.25\% to 3.96\% and lifting endurance from 17.94 to 24.15 goals per drop.}}

{\textbf{Successive reorientation.}
We vary the minimum number of consecutive goals required for a successful trial (Table~\ref{tab:modules}). The effect of gradient conditioning grows with sequence length. Removing it lowers trial success by 10.5 percentage points for one goal and 34.8 points for five. FastWhirl achieves a mean five-goal trial success rate of 61.9\% across the 15 unseen objects.}

\newpage
\subsection{\texorpdfstring{{System Identification for Sim-to-Real Transfer}}{System Identification for Sim-to-Real Transfer}}
\label{exp:4}
{To answer Q4, we test how closely our system identification method (DICE) reproduces joint angles and motor currents recorded on a BrainCo Revo3 right hand.
We fit DICE (Sec.~\ref{sec:sys}) and a PACE adaptation~\cite{pace} on the same recordings. {We then replay unseen command sequences in MuJoCo~\cite{mujoco}. Both methods use the same hand geometry and a default integration step of 2~ms.} The PACE adaptation fits joint inertia, damping, dry friction and a shared delay.}

{\textbf{Replay protocol.}
At each step, the simulated controller uses the recorded position command and its own joint angles and velocities to compute the requested current. A model that overestimates both motor torque and friction can still reproduce the measured joint motion. We therefore check whether the model also predicts the phase current needed to produce that motion.}

{\textbf{Coupled thumb motion.}}
{The two joints at the thumb base (CMP and CMR) share a pair of motors. {In Fig.~\ref{fig:thumb}}, the measured CMP angle peaks while the CMR angle is still decreasing. At 1.52~s, both models underestimate the CMP angle and overestimate the CMR angle. DICE tracks both angles more closely and better predicts the timing of the CMP peak.}
{Across the full test, the combined root mean square error (RMSE) falls from $1.533\degm$ to $0.968\degm$ (Table~\ref{tab:replay}).}
{The larger improvement occurs at the CMR joint, where RMSE falls from $1.74\degm$ to $0.98\degm$.}

\newpage
\begin{table}[!t]
\centering
\caption{{System identification on {unseen command sequences} (2~ms step). Reductions are relative to the PACE adaptation.}}
\label{tab:replay}
\small
\setlength{\tabcolsep}{2pt}
\renewcommand{\arraystretch}{1.22}
\begin{tabular*}{\columnwidth}{@{\extracolsep{\fill}}lrrr@{}}
\toprule
{Test} & {PACE RMSE$\downarrow$} & {DICE RMSE$\downarrow$} & {Reduction$\uparrow$}\\
\midrule
Broadband & $1.105^\circ$ & $\mathbf{1.034}^\circ$ & 6.4\%\\
Coupled thumb base & $1.533^\circ$ & $\mathbf{0.968}^\circ$ & 36.9\%\\
Fast steps & $1.133^\circ$ & $\mathbf{0.928}^\circ$ & 18.1\%\\
Higher damping & $3.497^\circ$ & $\mathbf{1.378}^\circ$ & 60.6\%\\
Small reversals & $0.747^\circ$ & $\mathbf{0.618}^\circ$ & 17.3\%\\
\midrule
Phase current & 186.3~mA & \textbf{110.1}~mA & 40.9\%\\
\bottomrule
\end{tabular*}
\end{table}

\begin{figure*}[!t]
\centering
\includegraphics[width=\textwidth]{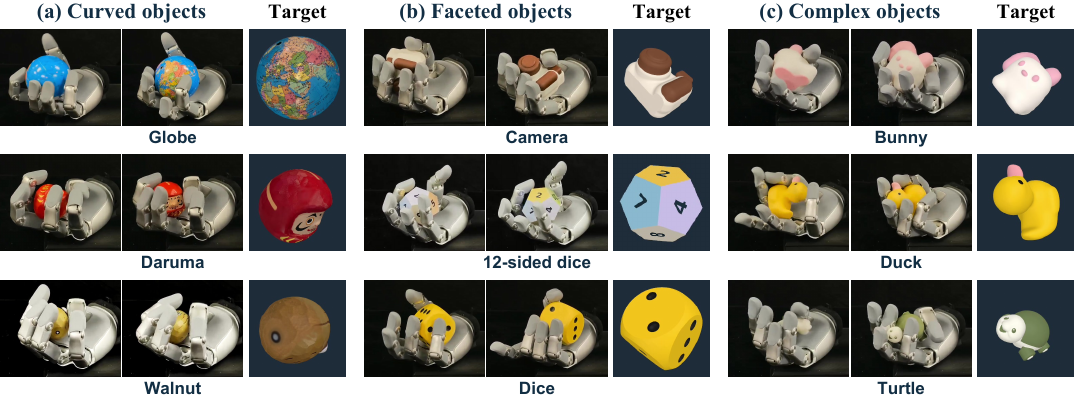}
\caption{{\textbf{Real World Experiments with a Revo~3 Hand.} A single multi-object policy reorients nine unseen objects. Each pair shows the hand moving the object toward the target pose on the right.}}
\label{fig:physical}
\end{figure*}

{\textbf{Five-finger replay.}
For broadband commands, DICE reduces angle RMSE by 6.4\% and phase current RMSE by 40.9\%. DICE gives lower angle RMSE at all four integration steps (Fig.~\ref{fig:replay}a) and lower current RMSE on all four tests (Fig.~\ref{fig:replay}b). The largest reduction in angle RMSE occurs when damping exceeds the fitting range, from $3.497\degm$ to $1.378\degm$.}

{The gains vary across joints. At the index finger's metacarpophalangeal joint, current RMSE falls from 174 to 112~mA, while angle RMSE rises from $1.15\degm$ to $1.24\degm$. For rapid steps, the 95th percentile of absolute angle error falls from $1.857\degm$ to $1.350\degm$, but the maximum rises from $15.112\degm$ to $15.907\degm$.}

{\textbf{Sensitivity to the integration step.}
Increasing the integration step from 1 to 12.5~ms raises joint angle RMSE by $0.096\degm$ for DICE and $0.302\degm$ for the PACE adaptation (Fig.~\ref{fig:replay}a).}

\newpage
\subsection{\texorpdfstring{{Zero-Shot Transfer to the Physical Hand}}{Zero-Shot Transfer to the Physical Hand}}
\label{exp:5}
\begin{figure}[!h]
\centering
\includegraphics[width=\columnwidth,trim={110bp 575bp 0bp 540bp},clip]{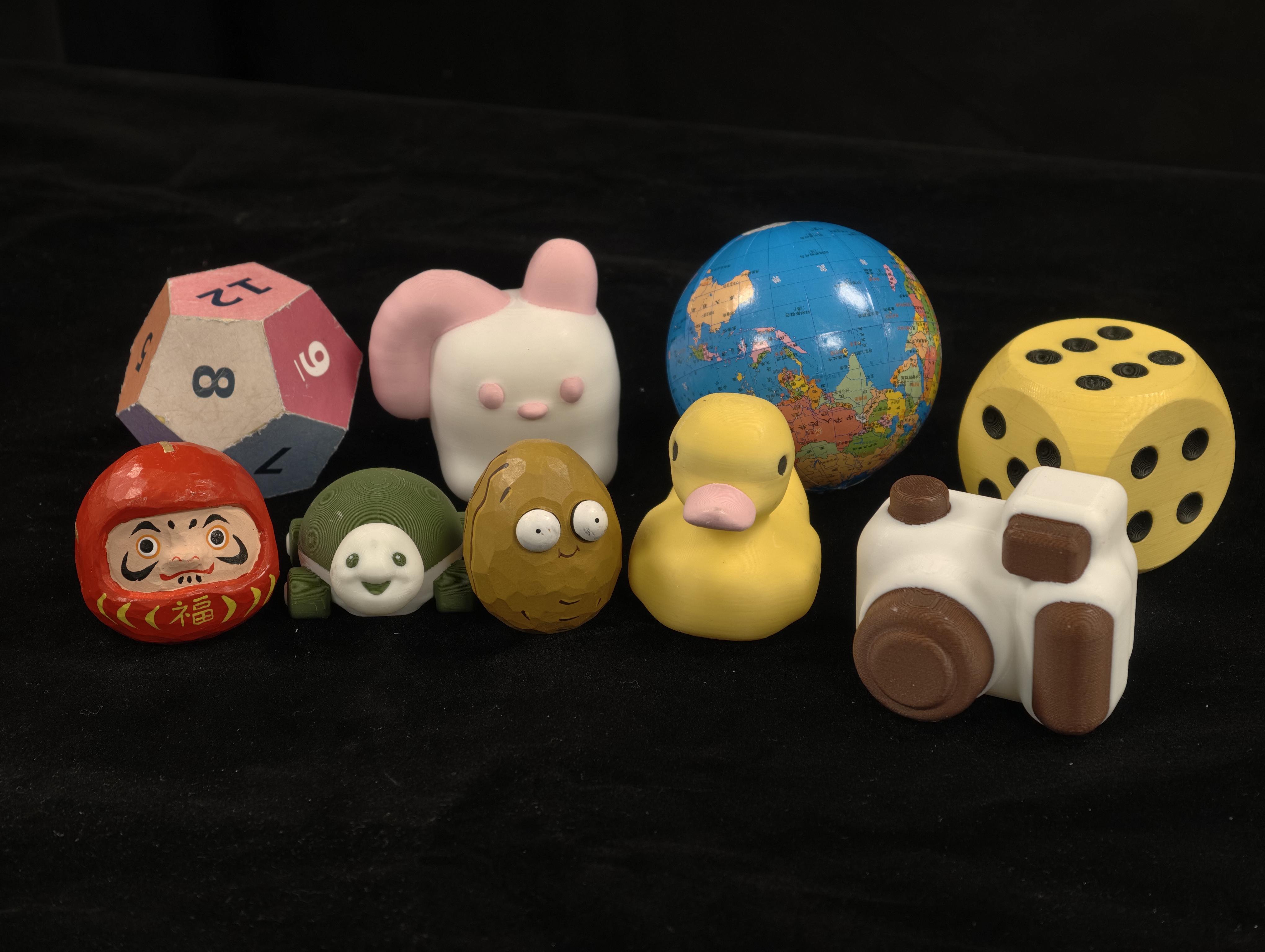}
\caption{{\textbf{The nine physical test objects.} The two dice flank the bunny and globe in the back row. From left to right, the front row shows the Daruma, turtle, walnut, duck and camera.}}
\label{fig:objects}
\end{figure}

{To answer Q5, we deploy a single multi-object policy on the Revo3 right hand and evaluate it zero-shot on nine unseen objects (Fig.~\ref{fig:physical}). The test set comprises three curved, three faceted and three complex objects (Fig.~\ref{fig:objects}). We conduct 20 trials per object.}

{\textbf{Trial success.}
We measure $\mathrm{SR}_{\geq 3}$ on hardware. A successful trial requires the hand to complete at least three consecutive goals in 20~s without dropping the object. Any drop counts as a failure, even after the third goal.}

{For each goal, the orientation error must stay below 0.15~rad and the angular speed below 0.5~rad/s for the same uninterrupted 0.50~s interval. The controller then advances to the next target without resetting the grasp. Each trial counts once.}

{\textbf{Results.}
FastWhirl succeeds in \textbf{170 of 180 trials (94.4\%)} on the physical hand (Table~\ref{tab:physical}). The policy succeeds in at least 19 of 20 trials on seven objects, including all 20 on the globe, 12-sided dice and bunny. The walnut and turtle account for six of the ten failures, with 17 successes each.}

{These results measure transfer to the nine physical objects. The larger angular tolerance on hardware (0.15~rad versus 0.10~rad in simulation) and the different object sets preclude a direct comparison of the two success rates.}

\begin{table}[!t]
\centering
{
\caption{FastWhirl zero-shot trial success on the Revo3 hand across nine unseen objects.}
\label{tab:physical}
\small
\renewcommand{\arraystretch}{1.30}
\begin{tabular*}{\columnwidth}{@{\extracolsep{\fill}}llcr@{}}
\toprule
Shape & Object & Successful trials$\uparrow$ & $\mathrm{SR}_{\geq 3}$ (\%)$\uparrow$\\
\midrule
Curved  & Globe        & 20/20 & 100\\
        & Daruma       & 19/20 & 95\\
        & Walnut       & 17/20 & 85\\
\midrule
Faceted & Camera       & 19/20 & 95\\
        & 12-sided dice & 20/20 & 100\\
        & Dice         & 19/20 & 95\\
\midrule
Complex & Bunny        & 20/20 & 100\\
        & Duck         & 19/20 & 95\\
        & Turtle       & 17/20 & 85\\
\midrule
\multicolumn{2}{@{}l}{\textbf{All nine objects}} & \textbf{170/180} & \textbf{94.4}\\
\bottomrule
\end{tabular*}
}
\end{table}

\newpage
\section{Discussion and Conclusion}
{FastWhirl substantially reduces the time and computational cost of training policies for in-hand reorientation. {A single NVIDIA RTX~5090 GPU is sufficient for both single-object and multi-object training.} Local geometry and gradient conditioning stabilize learning as contacts change, while twin world models help the policy maintain its grasp on unseen objects. {At the same time, DICE improves the accuracy of simulated joint motion and motor currents.} A single multi-object policy transfers zero-shot to the physical Revo3 hand and reliably reorients unseen objects of different shapes.}

{\textbf{Limitations.}
The policy lacks tactile feedback, so it cannot directly sense slip at the fingertips. It also struggles with thin, flat objects such as smartphones and rulers. In future work, we plan to incorporate tactile feedback and learn to reposition the fingertips along narrow edges.}

\clearpage
\IEEEtriggeratref{18}

\end{document}